\documentclass[letterpaper, 10 pt, conference]{RAL_template/ieeeconf}  

\IEEEoverridecommandlockouts                              

\usepackage{graphics} 
\usepackage{epsfig} 
\usepackage{mathptmx} 
\usepackage{times} 
\usepackage{amsmath} 
\usepackage{amssymb}  
\usepackage[caption=false,font=footnotesize]{subfig}
\usepackage{booktabs}
\usepackage{makecell}
\usepackage{adjustbox}
\usepackage{url}
\usepackage[mathcal]{euscript}
\usepackage{stfloats}
\usepackage{siunitx}

\title{\LARGE \bf
Bilinear Koopman Model Predictive Contouring Control
for Unmanned Surface Vessels
}

\author{Marko Kozlov$^{1, 3}$, Ervin Kamenar$^{1, 3}$, Igor Mezić$^{2, 3}$ and Jonatan Lerga$^{1}$
\thanks{*This work was fully supported by the IRI S3 project, Grant No.PK.1.1.12.0066; and the European Union – NextGenerationEU project Grant No. uniri-mzi-25-1 implemented through the University of Rijeka.}
\thanks{*Ervin Kamenar’s contribution to Koopman-based modeling control was supported in part by the Croatian Science Foundation under project UIP-2025-02-1541 (ASoRo).}
\thanks{$^{1}$Marko Kozlov, Ervin Kamenar, and Jonatan Lerga are with the
Faculty of Engineering, University of Rijeka, 51000 Rijeka, Croatia
(e-mail: marko.kozlov@riteh.uniri.hr; ekamenar@riteh.uniri.hr;
jonatan.lerga@riteh.uniri.hr).}
\thanks{$^{2}$Igor Mezić is with the Department of Mechanical Engineering,
University of California, Santa Barbara, CA 93101 USA
(e-mail: mezic@ucsb.edu).}
\thanks{$^{3}$Marko Kozlov, Ervin Kamenar, and Igor Mezić are also with
AIMdyn, Inc., Santa Barbara, CA 93101 USA.}
        }%

\begin{document}
\nocite{ral:bstcontrol}

\maketitle
\thispagestyle{empty}
\pagestyle{empty}

\begin{abstract}

High-speed path following requires unmanned surface vessels (USVs) to
anticipate turns while accounting for vessel dynamics and thrust limits.
This work presents bilinear Koopman model predictive contouring control
(BK-MPCC) for differential-thrust USVs. The controller jointly optimizes
path progress and thruster commands using a sequential quadratic programming with real-time iteration (SQP-RTI) solver.
Bilinear predictors identified from simulated and measured vessel data
using physics-informed observables and time-delay lifting achieved
average displacement errors of \qty{0.094}{\metre} and
\qty{0.130}{\metre}, respectively, over the \qty{2}{\second}
prediction horizon. Across three simulated benchmarks, BK-MPCC reduced
mean path root-mean-square error (RMSE) by 50--74\% and actuator-command total variation by
78--91\% relative to a line-of-sight guidance and proportional-integral control (LOS-PI) baseline, while shortening completion
times on all three paths. Physical trials validated BK-MPCC on the same
benchmarks and confirmed real-time onboard operation at a nominal
\qty{20}{\hertz} on the NVIDIA Jetson AGX Orin.

\end{abstract}


\section{Introduction}

    Unmanned surface vessels (USVs) support hydrographic surveys
    \cite{gogendeau2025asv}, environmental monitoring
    \cite{odetti2020swamp}, and autonomous navigation in maritime
    traffic \cite{kufoalor2020collision}.
    These applications require accurate path following despite
    uncertain dynamics and actuator limitations.
    Additionally, competitions such as the Monaco Energy Boat Challenge (MEBC)
    and Njord Challenge motivate predictive controllers that balance
    path-following accuracy and forward progress during high-speed
    maneuvers.
    
    USV path following commonly combines line-of-sight (LOS)
    guidance with proportional-integral-derivative (PID) motion
    control \cite{hung2023review,xu2023review}.
    Predictive extensions include LOS-based model predictive
    control (MPC) with actuator constraints and optimized
    lookahead \cite{oh2010losmpc}, and guidance that generates
    heading and surge-speed references for separate motion
    control \cite{bejarano2022predictive}.
    Model predictive contouring control (MPCC) jointly optimizes
    control inputs and progress along a geometric path,
    balancing speed and tracking accuracy as demonstrated in
    autonomous racing \cite{Liniger2015Racing} and quadrotor
    flight \cite{Romero2022MPCC}.
    For USVs, nonlinear MPCC with collision constraints has
    been demonstrated in outdoor experiments
    \cite{devries2022regulations}.
    
    Predictive control also requires models that combine accuracy
    with computationally practical online optimization.
    Learning vessel dynamics from measurements offers an
    alternative to hydrodynamic parameter identification,
    as demonstrated by neural-network MPC for USV station
    keeping \cite{chavezgalaviz2024nnmpc}, although real-time
    integration requires careful computational design
    \cite{salzmann2023neuralmpc}.
    Koopman-based models provide a structured representation
    of nonlinear dynamics through lifted observables, enabling
    linear predictors suited to efficient MPC
    \cite{korda2018linear}.
    Their use in USV station keeping \cite{li2024c3d} supports
    their relevance to vessel control, while Koopman-Dual Faceted
    Linearization has enabled integration with MPCC for autonomous
    excavation \cite{sotiropoulos2022koopmanmpcc}.
    
    Building on these developments, this work proposes a bilinear
    Koopman MPCC (BK-MPCC) for differential-thrust USVs.
    To the best of the authors' knowledge, bilinear Koopman
    prediction has not previously been used with MPCC
    for USV path following.
    The controller jointly optimizes path progress and individual
    thruster commands, targeting accurate, high-speed path
    following with real-time computation.
    
    The main contributions are summarized below:
    \begin{itemize}
        \item Identification and multi-step validation of bilinear Koopman
        models for the simulated and physical vessels using
        physics-informed observables and time-delay lifting.
    
        \item Integration of the bilinear predictor into an MPCC framework
        that jointly optimizes path progress and individual thruster commands
        subject to actuator constraints using a sequential quadratic programming real-time-iteration (SQP-RTI) solver.
    
        \item Evaluation of path-following performance on three benchmarks,
        with comparison against an LOS-PI baseline in simulation and
        validation of BK-MPCC on the physical vessel.
    \end{itemize}

\section{Materials and Methods}
 
\begin{figure}[bp]
        \centering
        \subfloat[]{
            \includegraphics[width=0.47\columnwidth, height=3.5cm]
                {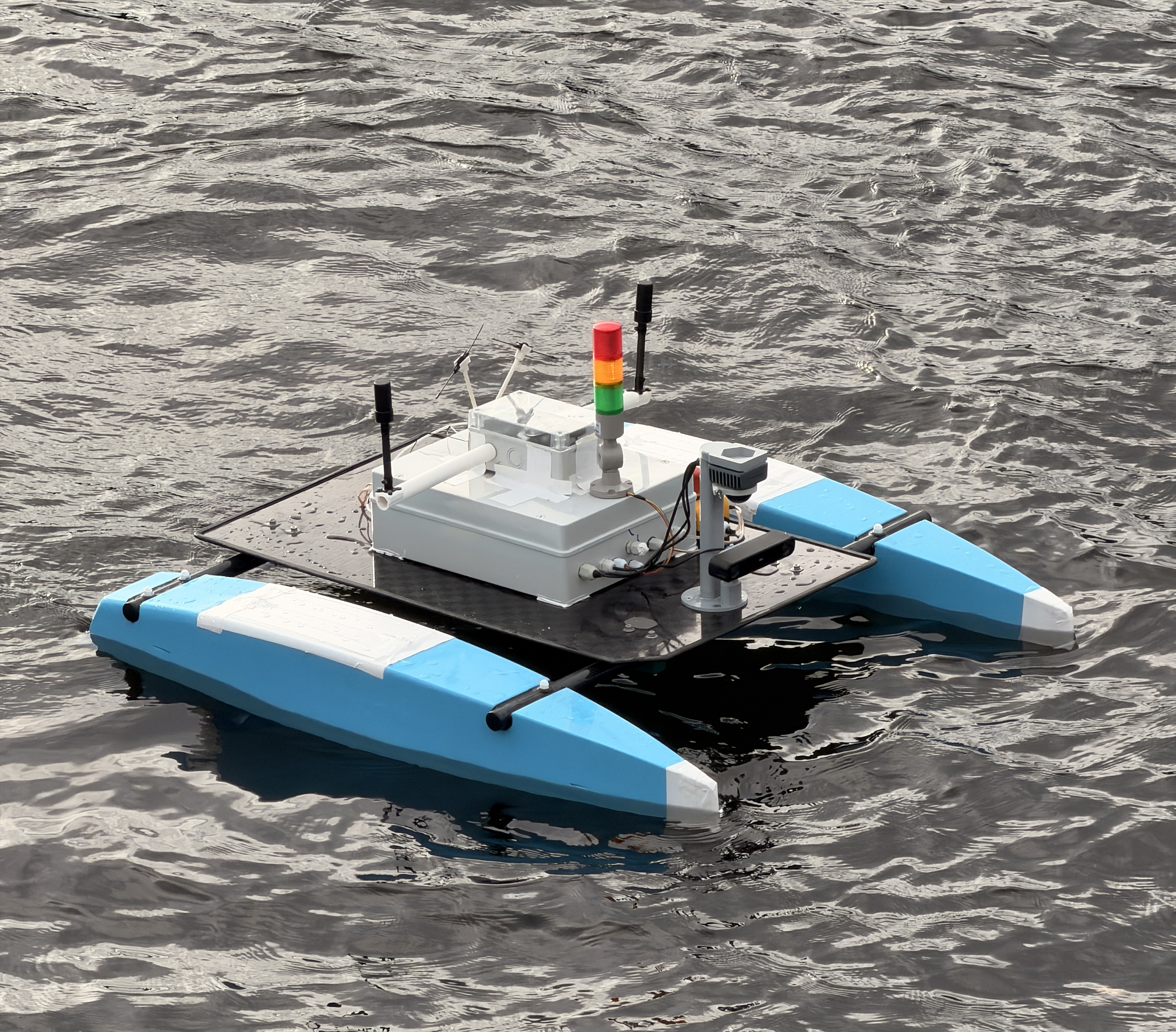}
            \label{fig:usv_physical}
        }
        \hfill
        \subfloat[]{
            \includegraphics[width=0.47\columnwidth, height=3.5cm]
                {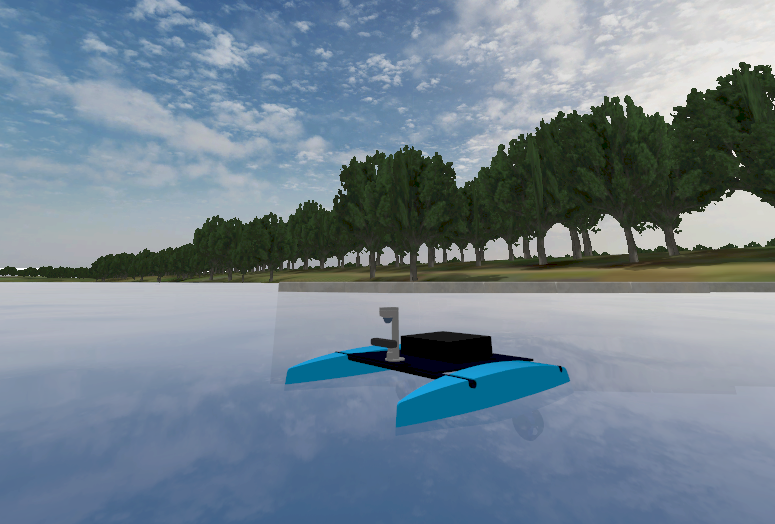}
            \label{fig:usv_simulation}
        }
        \caption{USV platform: (a) Physical differential-thrust catamaran (b) VRX Gazebo simulation model}
        \label{fig:usv_platform}
    \end{figure}

    The proposed method was developed and evaluated on a differential-thrust
    catamaran USV approximately \(1.2~\mathrm{m}\) long and \(1.0~\mathrm{m}\)
    wide. Fig.~\ref{fig:usv_platform} shows the physical vessel and its
    VRX Gazebo model. On the physical vessel, an NVIDIA Jetson AGX Orin
    Developer Kit runs the controller and receives odometry from a Pixhawk
    6X flight controller.
    Given a reference path, MPCC uses a bilinear Koopman predictor learned
    from vessel states and actuator commands to jointly optimize path
    progress and thrust under actuator constraints. 
    At each update, the model predicts future vessel states from recent measurements and candidate propulsion commands, while the first optimized input is applied in a receding-horizon manner.

    \subsection{System State and Control Representation}
    \label{sec:system_state_control}
    
        Vessel motion is represented in the horizontal plane,
        excluding heave, roll, and pitch from the prediction state.
        Position $(x,y)$ and heading $\psi$ are expressed in an
        East-North-Up inertial frame, while surge and sway velocities
        $(v_x,v_y)$ and yaw rate $\omega_z$ follow the
        Forward-Left-Up body-frame convention.
        The state at discrete time step $k$ is
        \begin{equation}
            \mathbf{x}_k =
            \begin{bmatrix}
                x_k &
                y_k &
                \cos\psi_k &
                \sin\psi_k &
                v_{x,k} &
                v_{y,k} &
                \omega_{z,k}
            \end{bmatrix}^{\top}
            \in\mathbb{R}^{n_x}.
            \label{eq:system_state}
        \end{equation}
        The differential-thrust control input is defined as
        \begin{equation}
            \mathbf{u}_k =
            \begin{bmatrix}
                u_{L,k} & u_{R,k}
            \end{bmatrix}^{\top}
            \in\mathcal{U}=[-1,1]^{n_u},
            \label{eq:control_input}
        \end{equation}

        where $u_{L,k}$ and $u_{R,k}$ are normalized port and
        starboard propulsion commands, respectively. Positive
        and negative values denote forward and reverse actuation.
        The predictor is identified directly from state-input data, without estimating hydrodynamic coefficients.
    
    \subsection{Data Collection}
    \label{sec:data_collection}
    
        In simulation, training data were collected using randomized surge
        velocity and yaw-rate targets to generate straight runs, turns in both
        directions, reversing, and stop-and-go maneuvers. The commands
        emphasized forward motion and turning. Surge velocity targets ranged
        from $-2.2$ to $2.8~\mathrm{m/s}$, and yaw-rate targets ranged from
        $-1.7$ to $1.7~\mathrm{rad/s}$. The targets were updated at intervals
        of $4$--$8~\mathrm{s}$, smoothed, and converted to differential-thrust
        commands. 
        
        Real-world training data were collected by manually
        operating the physical vessel. In both settings, estimated vessel
        states and applied propulsion commands were recorded at
        $20~\mathrm{Hz}$. The simulation and real-world training datasets
        contained $42\,174$ and $52\,776$ samples, respectively. Multi-step
        prediction accuracy was evaluated on separate trajectories collected
        under manual control in each setting.

    \subsection{Bilinear Koopman Prediction Model}
    
        \subsubsection{Koopman Operator for Controlled Dynamics}
        \label{sec:koopman_lifting}
        
            Consider the discrete-time controlled vessel dynamics
            \begin{equation}
                \mathbf{x}_{k+1}
                =
                \mathbf{F}(\mathbf{x}_k,\mathbf{u}_k).
                \label{eq:controlled_nonlinear_dynamics}
            \end{equation}
            Using Koopman operator theory, these dynamics can be described through
            functions of the state, called observables
            \cite{mezic2005spectral}. Each observable
            \(g:\mathcal{X}\rightarrow\mathbb{R}\) represents a state
            component or a nonlinear combination of components.
            Collecting their values forms a lifted representation,
            \begin{equation}
                \boldsymbol{\phi}(\mathbf{x})
                =
                \begin{bmatrix}
                    g_1(\mathbf{x}) & \cdots & g_{n_\phi}(\mathbf{x})
                \end{bmatrix}^{\top},
                \label{eq:observable_vector}
            \end{equation}
            whose evolution is used to predict vessel motion.
        
            For a fixed input \(\mathbf{u}\), the next observable
            value is \(g(\mathbf{F}(\mathbf{x},\mathbf{u}))\).
            The Koopman operator \(\mathcal{K}_{\mathbf{u}}\)
            describes this evolution through
            \begin{equation}
                [\mathcal{K}_{\mathbf{u}}g](\mathbf{x})
                =
                g(\mathbf{F}(\mathbf{x},\mathbf{u})).
                \label{eq:controlled_koopman_operator}
            \end{equation}
            Thus, evaluating \(\mathcal{K}_{\mathbf{u}_k}g\) at
            \(\mathbf{x}_k\) gives \(g(\mathbf{x}_{k+1})\).
            Although \(\mathbf{F}\) may be nonlinear, the operator
            acts linearly on observable functions for each fixed input:
            
            \begin{equation}
                \mathcal{K}_{\mathbf{u}}(\alpha g_1+\beta g_2)
                =
                \alpha\mathcal{K}_{\mathbf{u}}g_1
                +
                \beta\mathcal{K}_{\mathbf{u}}g_2,
                \label{eq:koopman_linearity}
            \end{equation}
            where \(\alpha,\beta\) are scalars. The operator generally
            acts on an infinite-dimensional function space, so a
            finite dictionary need not capture this evolution exactly.
            Practical prediction therefore approximates the evolution
            within the dictionary's span, yielding a finite-dimensional
            model of the lifted representation
            \cite{williams2015data}.

        \subsubsection{Bilinear Koopman Model}
        \label{sec:bilinear_koopman_model}
    
            Let \(\mathbf{z}_k\) denote the
            finite-dimensional lifted state, whose construction is
            described in Section~\ref{sec:model_identification}.
            The resulting model approximates the Koopman dynamics
            within the selected observable space
            \cite{williams2015data}. However, linearity of the Koopman
            operator with respect to observables does not imply linear
            dependence of the lifted dynamics on the control input \cite{bruder2021advantages}.
            A standard finite-dimensional approximation of controlled
            Koopman dynamics represents the lifted-state evolution as
            \begin{equation}
                \widehat{\mathbf{z}}_{k+1}
                =
                \mathbf{A}\mathbf{z}_k
                +
                \mathbf{B}\mathbf{u}_k,
                \label{eq:affine_koopman_model}
            \end{equation}
            where \(\mathbf{A}\) describes the autonomous lifted-state
            dynamics and \(\mathbf{B}\) describes the additive contribution
            of the control input. In this formulation, the input contribution
            is independent of the current lifted state.
            To represent state-dependent control effects, this formulation
            is extended with products between the control inputs and the
            lifted state, yielding the bilinear Koopman model
            \cite{bruder2021advantages}
            \begin{equation}
                \widehat{\mathbf{z}}_{k+1}
                =
                \mathbf{A}\mathbf{z}_k
                +
                \mathbf{B}\mathbf{u}_k
                +
                \sum_{i=1}^{n_u}
                u_{i,k}\mathbf{N}_i\mathbf{z}_k,
                \label{eq:bilinear_koopman_model}
            \end{equation}
            where
            \(\mathbf{A}\in\mathbb{R}^{n_z\times n_z}\),
            \(\mathbf{B}\in\mathbb{R}^{n_z\times n_u}\), and
            \(\mathbf{N}_i\in\mathbb{R}^{n_z\times n_z}\).
            Each matrix \(\mathbf{N}_i\) describes the interaction between
            the lifted state and the corresponding propulsion input.

        \subsubsection{Model Identification}
        \label{sec:model_identification}
        
            The model is identified from the training trajectories in
            Section~\ref{sec:data_collection}, treating each trajectory
            as a separate episode so that delay histories and training
            pairs do not cross episode boundaries. Physical states
            are standardized as
            \begin{equation}
                \widetilde{\mathbf{x}}_k
                =
                \boldsymbol{\Sigma}_x^{-1}
                (\mathbf{x}_k-\boldsymbol{\mu}_x),
                \label{eq:state_standardization}
            \end{equation}
            where $\boldsymbol{\mu}_x$ and
            $\boldsymbol{\Sigma}_x
            =\operatorname{diag}(\sigma_1,\ldots,\sigma_{n_x})$
            contain the training-set means and standard deviations.
            The same transformation is used during evaluation and
            online prediction, while propulsion inputs are not further
            standardized.
            The current state lifting combines the standardized
            state with physics-informed observables:
            \begin{equation}
                \boldsymbol{\varphi}(\widetilde{\mathbf{x}}_k)
                =
                \begin{bmatrix}
                    \widetilde{\mathbf{x}}_k^{\top} &
                    \mathbf{h}(\widetilde{\mathbf{x}}_k)^{\top}
                \end{bmatrix}^{\top}.
                \label{eq:instantaneous_koopman_lifting}
            \end{equation}

            A tensor-product basis provides a systematic way to generate candidate
            observables by multiplying functions of individual state components.
            Different sets of monomials in the velocity and heading components were
            tested, along with additional combinations.
            Some combinations improved Koopman prediction accuracy, while others
            degraded it. Vessel kinematics and hydrodynamics
            \cite{fossen2021handbook} guided the selection, and the set that yielded
            the best predictions among those tested was retained. The resulting
            dictionary contains $n_h=12$ nonlinear observables 
            motivated by planar kinematics, Coriolis--centripetal coupling, and
            nonlinear damping, respectively.
            For readability, component-wise tildes are omitted in the following expression:
            \begin{equation}
                \mathbf{h}(\widetilde{\mathbf{x}}_k)
                =
                \left[
                \begin{aligned}
                    &v_{x,k}\cos\psi_k-v_{y,k}\sin\psi_k,\\
                    &v_{x,k}\sin\psi_k+v_{y,k}\cos\psi_k,\\
                    &\omega_{z,k}\sin\psi_k,\quad
                     \omega_{z,k}\cos\psi_k,\\
                    &\omega_{z,k}^{2}\sin\psi_k,\quad
                     \omega_{z,k}^{2}\cos\psi_k,\\
                    &\sqrt{v_{x,k}^{2}+v_{y,k}^{2}},\quad
                     v_{x,k}\omega_{z,k},\quad v_{y,k}\omega_{z,k},\\
                    &v_{x,k}|v_{x,k}|,\quad
                     v_{y,k}|v_{y,k}|,\quad
                     \omega_{z,k}|\omega_{z,k}|
                \end{aligned}
                \right]^{\top}.
                \label{eq:physics_informed_dictionary}
            \end{equation}

            Temporal information is incorporated through a
            Hankel-inspired delay embedding
            \cite{arbabi2017ergodic}:
            \begin{equation}
                \mathbf{z}_k
                =
                \begin{bmatrix}
                    \boldsymbol{\varphi}_{k-d+1}^{\top} &
                    \cdots &
                    \boldsymbol{\varphi}_k^{\top}
                \end{bmatrix}^{\top}
                \in\mathbb{R}^{n_z},
                \label{eq:delay_embedded_lifted_state}
            \end{equation}
            where
            $\boldsymbol{\varphi}_k
            =\boldsymbol{\varphi}(\widetilde{\mathbf{x}}_k)$
            and $n_z=d(n_x+n_h)$.
            Based on multi-step prediction accuracy, the lifting depths were set
            to $d=2$ in simulation and $d=4$ in real-world experiments, which
            represent the current observation and one or three preceding samples,
            respectively. This state history helps capture dynamics that the current state
            dictionary may miss.
        
            For each episode $e$, consecutive lifted states and
            their corresponding inputs form the snapshot matrices
            \begin{equation}
                \begin{gathered}
                    \mathbf{X}^{e}=[\mathbf{z}_{k_0},\ldots,\mathbf{z}_{n_e-1}],\quad
                    \mathbf{Y}^{e}=[\mathbf{z}_{k_0+1},\ldots,\mathbf{z}_{n_e}],\\
                    \mathbf{U}^{e}=[\mathbf{u}_{k_0},\ldots,\mathbf{u}_{n_e-1}].
                \end{gathered}
                \label{eq:episode_snapshot_matrices}
            \end{equation}
            where $k_0$ and $n_e$ are the first valid lifted-state
            index and final sample index, respectively.
            Concatenating episodes column-wise gives
            $\mathbf{X},\mathbf{Y}\in\mathbb{R}^{n_z\times M}$
            and $\mathbf{U}\in\mathbb{R}^{n_u\times M}$,
            with $M$ valid training samples.
        
            The regression matrix includes the lifted states,
            inputs, and their bilinear products:
            \begin{equation}
                \boldsymbol{\Phi}
                =
                \begin{bmatrix}
                    \mathbf{X}^{\top} &
                    \mathbf{U}^{\top} &
                    (\mathbf{X}\mathbf{U}_1)^{\top} &
                    \cdots &
                    (\mathbf{X}\mathbf{U}_{n_u})^{\top}
                \end{bmatrix}^{\top},
                \label{eq:bilinear_snapshot_regressor}
            \end{equation}
            where
            $\mathbf{U}_i=\operatorname{diag}(U_{i,1},\ldots,U_{i,M})$
            scales each snapshot by its corresponding input.
            With
            \begin{equation}
                \boldsymbol{\Theta}
                =
                \begin{bmatrix}
                    \mathbf{A} & \mathbf{B} &
                    \mathbf{N}_1 & \cdots & \mathbf{N}_{n_u}
                \end{bmatrix},
                \label{eq:bilinear_parameter_matrix}
            \end{equation}
            the minimum-norm least-squares estimate is
            \cite{williams2015data,bruder2021advantages}
            \begin{equation}
                \boldsymbol{\Theta}^{\star}
                =
                \boldsymbol{Y}\boldsymbol{\Phi}^{\dagger}
                \in
                \underset{\boldsymbol{\Theta}}{\operatorname{arg\,min}}
                \|\mathbf{Y}-\boldsymbol{\Theta}\boldsymbol{\Phi}\|_F^2,
                \label{eq:bilinear_koopman_solution}
            \end{equation}
            where $(\cdot)^\dagger$ denotes the Moore-Penrose
            pseudoinverse. The model matrices are extracted from
            the corresponding blocks of $\boldsymbol{\Theta}^{\star}$.
        
            Since the standardized state is included in the
            dictionary, a selection matrix $C_x$ extracts it from
            the latest delay block. Physical-state predictions
            are therefore recovered as
            \begin{equation}
                \widehat{\mathbf{x}}_k
                =
                J_{\mathrm{phys}}\mathbf{z}_k+\boldsymbol{\mu}_x,
                \qquad
                J_{\mathrm{phys}}=\boldsymbol{\Sigma}_x C_x,
                \label{eq:physical_state_reconstruction}
            \end{equation}
            allowing MPCC costs and constraints to be evaluated
            in physical coordinates.

    \subsection{Reference Path Representation and Arc-Length Parameterization}
    \label{sec:mpcc_path_preprocessing}
    
        MPCC uses a geometric progress coordinate
        $s\in[0,L]$ to obtain the reference position and tangent
        without prescribing a time-dependent trajectory
        \cite{Liniger2015Racing,Romero2022MPCC}.
        Here, the supplied smoothed path is represented by
        piecewise-linear segments, preserving its geometry
        without additional spline fitting.
        Fig.~\ref{fig:mpcc_path_preprocessing} summarizes
        the construction and its use in MPCC.
    
        After removing consecutive duplicate points, the path
        consists of vertices
        $\mathcal{P}=\{\mathbf{p}_0,\ldots,\mathbf{p}_M\}$,
        with $\mathbf{p}_i=[x_i\;y_i]^{\mathrm T}$.
        Segment vectors $\mathbf{d}_i=\mathbf{p}_{i+1}-\mathbf{p}_i$
        and lengths $l_i=\|\mathbf{d}_i\|_2$ define the
        cumulative arc length:
        \begin{equation}
            s_0=0,\qquad
            s_{i+1}=s_i+l_i,\qquad
            L=s_M.
            \label{eq:path_arc_length}
        \end{equation}

        For segment $i$, the reference position and unit
        tangent are
        \begin{align}
            \mathbf{r}(s)
            &=\mathbf{p}_i+\frac{s-s_i}{l_i}\mathbf{d}_i,
            \label{eq:path_interpolation}\\
            \mathbf{t}(s)
            &=\frac{\mathbf{d}_i}{l_i}.
            \label{eq:path_tangent}
        \end{align}
        Thus, the position is continuous and the tangent is
        piecewise constant.
        At each control update, the vessel position
        $\mathbf{p}=[x\;y]^{\mathrm T}$ is projected onto the
        path. Candidate segments intersect the interval
        $[s_{\mathrm{hint}}-w_{\mathrm b},
          s_{\mathrm{hint}}+w_{\mathrm f}]$,
        where $s_{\mathrm{hint}}$ is the previous projection
        coordinate and $w_{\mathrm b},w_{\mathrm f}$ are
        backward and forward search distances. This limits
        computation and helps maintain path association near
        adjacent or intersecting path sections.
        The closest point on each candidate segment is
        \begin{equation}
                \hat{\alpha}_i
                =
                \operatorname{clip}
                \left(
                    \frac{(\mathbf{p}-\mathbf{p}_i)^{\mathrm T}
                          \mathbf{d}_i}
                         {\mathbf{d}_i^{\mathrm T}\mathbf{d}_i},
                    0,1
                \right),\qquad
                \mathbf{q}_i
                =\mathbf{p}_i+\hat{\alpha}_i\mathbf{d}_i.
            \label{eq:path_projection}
        \end{equation}
        Selecting the nearest candidate gives
        \begin{equation}
            i^*=\arg\min_i\|\mathbf{p}-\mathbf{q}_i\|_2^2,
            \qquad
            s_{\mathrm{proj}}
            =s_{i^*}+\hat{\alpha}_{i^*}l_{i^*}.
            \label{eq:path_projection_s}
        \end{equation}
        The projection updates $s_{\mathrm{hint}}$ and provides
        $s_{\mathrm{proj}}$ for initializing the MPCC formulation
        in Section~\ref{sec:mpcc_formulation}.


    \subsection{Bilinear Koopman Model Predictive Contouring Control} \label{sec:mpcc_formulation}
        
        MPCC jointly optimizes
        vessel motion and progress along a geometric reference
        path~\cite{Lam2010MPCC}, balancing path-following accuracy,
        advancement, and actuator effort.
        Vessel motion is predicted using the bilinear Koopman model
        in~\eqref{eq:bilinear_koopman_model}.
        This choice was motivated by preliminary tests with the linear
        model in~\eqref{eq:affine_koopman_model}, which yielded less
        accurate predictions and failed to maintain path following
        under the same MPCC configuration.

        \subsubsection{Prediction and Path-Following Errors}

            \begin{figure*}[!b]
                \centering
                \begin{minipage}[t]{0.42\textwidth}
                    \vspace{25pt}
                    \centering
                    \includegraphics[width=\linewidth]
                        {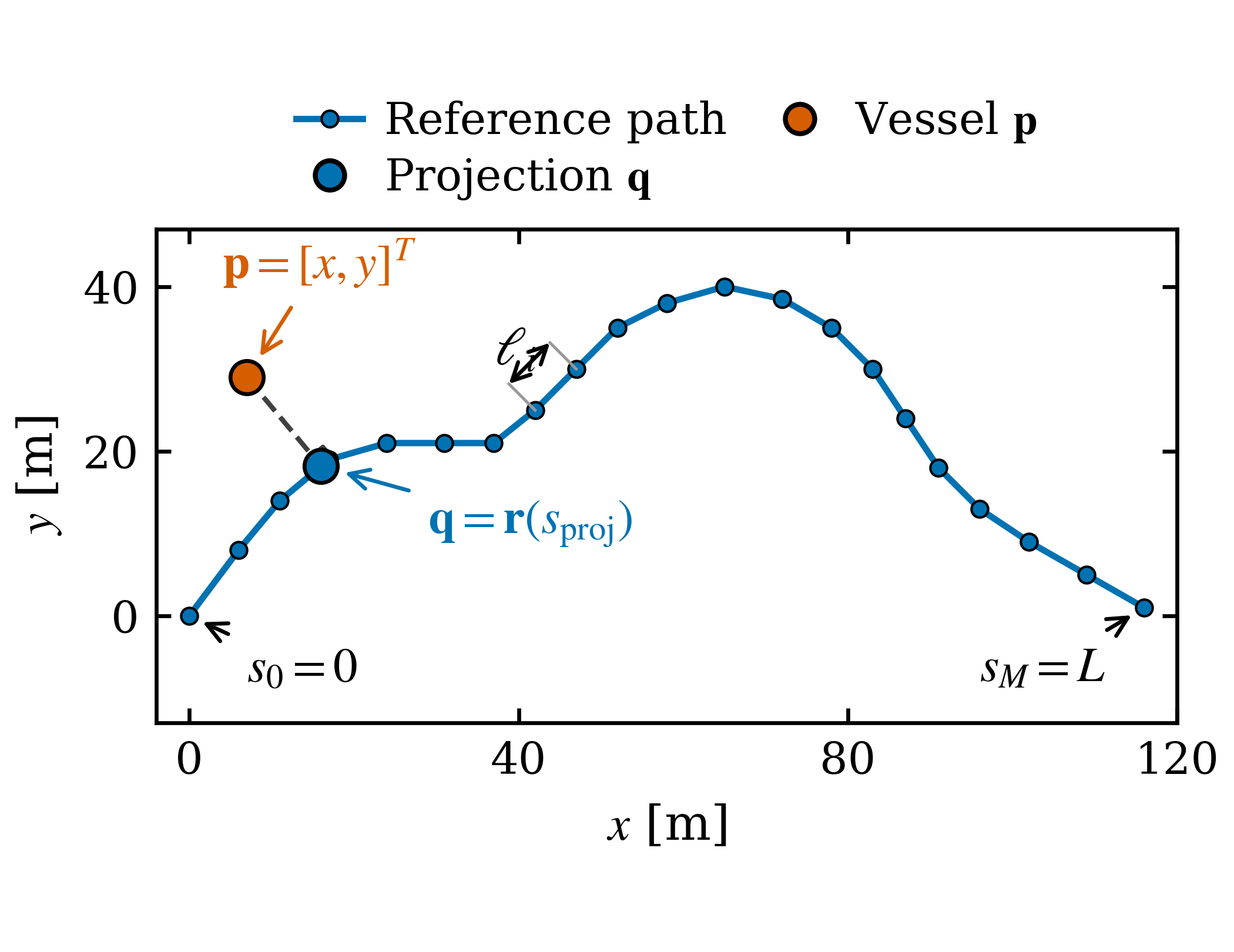}
                    \caption{Reference path representation and its use in MPCC.}
                    \label{fig:mpcc_path_preprocessing}
                \end{minipage}
                \hfill
                \begin{minipage}[t]{0.56\textwidth}
                    \vspace{0pt}
                    \centering
                    \includegraphics[width=\linewidth]
                        {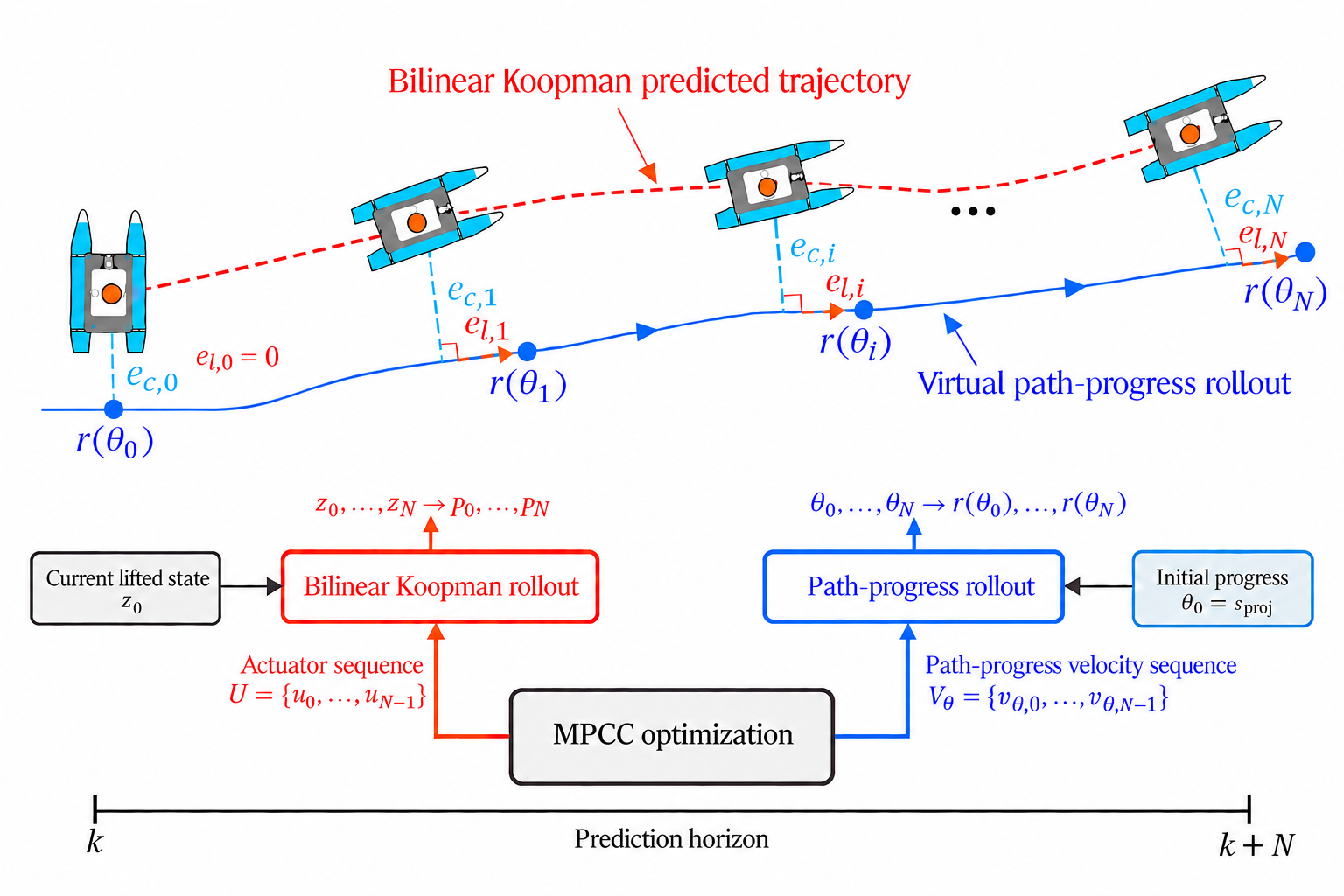}
                    \caption{Coupled prediction of vessel motion and
                        reference-path progression over the MPCC horizon.}
                    \label{fig:mpcc_rollout}
                \end{minipage}
            \end{figure*}

            Fig.~\ref{fig:mpcc_rollout} illustrates how MPCC compares the vessel
            motion predicted by the bilinear Koopman model with the motion of a
            virtual reference point along the path. At prediction step \(k\), the
            arc-length coordinate \(\theta_k\) locates the reference point at
            \(\mathbf r(\theta_k)\) through~\eqref{eq:path_interpolation}.
            The virtual path-progress speed \(v_{\theta,k}\) advances this
            coordinate over each interval of duration \(\Delta t\) according to
            \begin{equation}
                \theta_{k+1}=\theta_k+\Delta t\,v_{\theta,k}.
                \label{eq:mpcc_theta_dynamics}
            \end{equation}
            
            The contouring and lag errors connect these two predictions by comparing
            \(\mathbf r(\theta_k)\) with the vessel position
            \(\mathbf p_k=[x_k,y_k]^{\mathrm T}\), recovered from the predicted
            lifted state using~\eqref{eq:physical_state_reconstruction}. The
            contouring error measures the vessel's lateral displacement from the
            local path segment, while the lag error measures how far the vessel
            lies ahead of or behind the reference point along the path tangent.
            For \(\mathbf e_k=\mathbf p_k-\mathbf r(\theta_k)\), these errors are
            \begin{equation}
                e_{\mathrm c,k}=\mathbf n(\theta_k)^{\mathrm T}\mathbf e_k,
                \qquad
                e_{\mathrm l,k}=\mathbf t(\theta_k)^{\mathrm T}\mathbf e_k,
                \label{eq:mpcc_errors}
            \end{equation}
            where \(\mathbf t(\theta)\) is the unit tangent
            from~\eqref{eq:path_tangent} and
            \(\mathbf n(\theta)=[-t_y(\theta),t_x(\theta)]^{\mathrm T}\) is the
            unit normal.
            
            At each control update, the current lifted state \(\mathbf z_0\) and
            the projected path coordinate \(\theta_0=s_{\mathrm{proj}}\)
            from~\eqref{eq:path_projection_s} provide fixed initial conditions
            for the vessel and reference predictions, respectively. Over \(N\)
            prediction intervals, the controller jointly optimizes the actuator
            commands \(U=\{\mathbf u_0,\ldots,\mathbf u_{N-1}\}\) and the virtual
            path-progress speeds \(V_\theta=\{v_{\theta,0},\ldots,v_{\theta,N-1}\}\).
            The resulting reference speed therefore adapts to the predicted vessel
            motion without a prescribed speed profile or a requirement that it
            equal the vessel's longitudinal velocity.

        \subsubsection{Objective Function and Constraints}
        
            The objective combines geometric tracking and heading alignment
            ($J_{\mathrm{geom}}$), a reverse-motion penalty
            ($J_{\mathrm{motion}}$), actuator effort and command variation
            ($J_{\mathrm{input}}$), and virtual-speed variation
            ($J_{\mathrm{virtual}}$), while rewarding path progress
            ($J_{\mathrm{progress}}$):
            \begin{equation}
                J
                =
                J_{\mathrm{geom}}
                +J_{\mathrm{motion}}
                +J_{\mathrm{input}}
                +J_{\mathrm{virtual}}
                +J_{\mathrm{progress}}.
                \label{eq:mpcc_total_cost}
            \end{equation}
            The individual contributions are
            \begin{align}
                J_{\mathrm{geom}}
                &=
                \sum_{k=0}^{N}
                \left[
                    q_{\mathrm c,k}e_{\mathrm c,k}^{2}
                    +q_{\mathrm l,k}e_{\mathrm l,k}^{2}
                    +q_{\mathrm h}
                    \left(
                        1-\hat{\mathbf h}_k^{\mathrm T}\mathbf t(\theta_k)
                    \right)
                \right],
                \label{eq:mpcc_geometric_cost}\\
                J_{\mathrm{motion}}
                &=
                q_{\mathrm{rev}}
                \sum_{k=0}^{N}[-v_{x,k}]_+^{2},
                \label{eq:mpcc_reverse_motion_cost}\\
                J_{\mathrm{input}}
                &=
                \sum_{k=0}^{N-1}
                \left[
                    \mathbf u_k^{\mathrm T}R\mathbf u_k
                    +\Delta\mathbf u_k^{\mathrm T}R_d\Delta\mathbf u_k
                \right],
                \label{eq:mpcc_input_cost}\\
                J_{\mathrm{virtual}}
                &=
                q_{\Delta v_\theta}
                \sum_{k=1}^{N-1}
                (v_{\theta,k}-v_{\theta,k-1})^2,
                \label{eq:mpcc_virtual_cost}\\
                J_{\mathrm{progress}}
                &=
                -q_{\mathrm{progress}}(\theta_N-\theta_0).
                \label{eq:mpcc_progress_cost}
            \end{align}
            The geometric cost in~\eqref{eq:mpcc_geometric_cost} penalizes the
            contouring and lag errors in~\eqref{eq:mpcc_errors} and favors alignment
            of the normalized heading vector \(\hat{\mathbf h}_k\), formed from the
            cosine and sine of yaw, with the local path tangent. The weights
            \(q_{\mathrm c,k}\) and \(q_{\mathrm l,k}\) allow these errors to carry
            different weights at the terminal step N. The progress reward
            in~\eqref{eq:mpcc_progress_cost} encourages the virtual reference point
            to advance along the path, while the lag penalty keeps its pace tied to
            the predicted vessel motion. The reverse-motion term
            in~\eqref{eq:mpcc_reverse_motion_cost} uses \([a]_+=\max(a,0)\) to
            penalize only negative longitudinal velocity, and the virtual-speed
            penalty in~\eqref{eq:mpcc_virtual_cost} discourages abrupt speed changes
            between prediction steps.
            
            The objective is minimized subject to the bilinear Koopman
            dynamics~\eqref{eq:bilinear_koopman_model}, the virtual-progress
            dynamics~\eqref{eq:mpcc_theta_dynamics}, and the bounds
            \begin{equation}
                \mathbf u_{\min}\leq\mathbf u_k\leq\mathbf u_{\max},
                \qquad
                0\leq v_{\theta,k}\leq v_{\theta,\max},
                \qquad
                0\leq\theta_k\leq L.
                \label{eq:mpcc_bounds}
            \end{equation}
            These bounds limit actuator commands and ensure that the virtual
            reference point advances monotonically within the path domain.
                 
    \subsection{Condensed SQP-RTI Solution} \label{sec:mpcc_solver}
    
        The nonlinear MPCC problem formulated in
        Section~\ref{sec:mpcc_formulation} is solved using a fully condensed,
        single-shooting SQP-RTI scheme~\cite{diehl2009efficient}.
        At each control cycle, the previous solution provides a nominal
        prediction. The effect of input corrections on this prediction
        is approximated locally, yielding a quadratic program (QP).
        Only one SQP step is performed before updating the control command.
    
        \subsubsection{Local Approximation and Condensing}
        
            The actuator and virtual path-progress velocity sequences from the
            preceding control cycle are shifted by one prediction stage to
            obtain the nominal sequences \(\bar U\) and \(\bar V_\theta\).
            Starting from the current lifted state \(\mathbf z_0\) and
            progress estimate \(\theta_0\), the bilinear Koopman model
            \eqref{eq:bilinear_koopman_model} and progress dynamics
            \eqref{eq:mpcc_theta_dynamics} generate the nominal trajectories
            \(\bar Z\) and \(\bar\Theta\).
            The effect of actuator corrections is approximated by linearizing the bilinear model along this nominal trajectory:
            \begin{equation}
                \delta\mathbf z_{k+1}
                =
                A_k\delta\mathbf z_k+B_k\delta\mathbf u_k,
                \label{eq:solver_linearized_dynamics}
            \end{equation}
            where
            \begin{equation}
                A_k
                =
                A+\sum_{i=1}^{n_u}\bar u_{i,k}N_i,
                \qquad
                B_{k,:,i}
                =
                B_{:,i}+N_i\bar{\mathbf z}_k.
                \label{eq:solver_jacobians}
            \end{equation}
            Here, $\delta\mathbf z_k$ and $\delta\mathbf u_k$ denote
            deviations from the nominal states and inputs.
            With $\delta\mathbf z_0=\mathbf 0$, forward propagation
            of~\eqref{eq:solver_linearized_dynamics} gives
            \begin{equation}
                \delta\mathbf z_k=S_k\delta U,
                \qquad
                \delta U
                =
                \begin{bmatrix}
                    \delta\mathbf u_0^{\mathrm T} &
                    \cdots &
                    \delta\mathbf u_{N-1}^{\mathrm T}
                \end{bmatrix}^{\mathrm T}.
                \label{eq:solver_state_sensitivity}
            \end{equation}
            The sensitivity matrix \(S_k\) collects the influence of the
            preceding actuator corrections on the lifted state at stage \(k\).
            Similarly, the affine progress dynamics give the exact relation
            \begin{equation}
                \delta\theta_k=T_k\delta V_\theta,
                \qquad
                \delta V_\theta
                =
                \begin{bmatrix}
                    \delta v_{\theta,0} &
                    \cdots &
                    \delta v_{\theta,N-1}
                \end{bmatrix}^{\mathrm T},
                \label{eq:solver_theta_sensitivity}
            \end{equation}
            where \(T_k\) has entries \(\Delta t\) for stages preceding \(k\)
            and zero elsewhere.
            Substituting these relations into the objective and constraints
            eliminates the predicted states, leaving only the input
            corrections as QP variables:
            \begin{equation}
                \delta
                =
                \begin{bmatrix}
                    \delta U^{\mathrm T} &
                    \delta V_\theta^{\mathrm T}
                \end{bmatrix}^{\mathrm T}.
                \label{eq:solver_qp_variables}
            \end{equation}

        \subsubsection{QP and Real-Time Update}
        
            The least-squares terms in the objective \eqref{eq:mpcc_total_cost} are approximated using
            a Gauss-Newton construction~\cite{houska2011autogenerated}.
            For a residual $r_k(\mathbf z_k,\theta_k)$, the condensed
            sensitivities $S_k$ and $T_k$ give
            \begin{equation}
                r_k(\delta)
                \approx
                \bar r_k+\mathbf a_k^{\mathrm T}\delta,
                \label{eq:solver_residual_linearization}
            \end{equation}
            where $\bar r_k$ is the nominal residual and
            \begin{equation}
                \mathbf a_k^{\mathrm T}
                =
                \begin{bmatrix}
                    \dfrac{\partial r_k}{\partial\mathbf z_k}S_k
                    &
                    \dfrac{\partial r_k}{\partial\theta_k}T_k
                \end{bmatrix}.
                \label{eq:solver_residual_sensitivity}
            \end{equation}
            With derivatives evaluated along the nominal trajectory,
            $\mathbf a_k^{\mathrm T}$ maps input corrections to
            first-order changes in the predicted residual.
            Substituting these linearized residuals into their weighted
            squared penalties yields a quadratic objective approximation.
            This Gauss--Newton construction requires only first-order
            derivatives and produces a positive semidefinite Hessian
            approximation for nonnegative weights.
            The resulting convex QP is
            \begin{equation}
                    \min_{\delta}\quad
                    \frac{1}{2}\delta^{\mathrm T}P\delta
                    +\mathbf q^{\mathrm T}\delta
                    \quad
                    \mathrm{s.t.}\quad
                    \mathbf l
                    \leq A_{\mathrm{QP}}\delta
                    \leq\mathbf u,
                \label{eq:solver_final_qp}
            \end{equation}
            where $P$ and $\mathbf q$ collect the quadratic and linear
            objective contributions.
            The constraint matrix $A_{\mathrm{QP}}$ and bounds
            $\mathbf l$ and $\mathbf u$ enforce~\eqref{eq:mpcc_bounds}
            on the corrected input sequences and path progress.
            The QP is solved using operator splitting quadratic program (OSQP) library~\cite{stellato2020osqp},
            with the numerical problem data updated at each control cycle followed by a full SQP-RTI update of the nominal sequences.
            \begin{equation}
                    U_{\mathrm{cand}}
                    =\bar U+\delta U^\star,\quad
                    V_{\theta,\mathrm{cand}}
                    =\bar V_\theta+\delta V_\theta^\star.
                \label{eq:solver_rti_update}
            \end{equation}
            The candidate is accepted only if the QP converges and all values are finite.
            The first actuator command of the accepted sequence is applied
            to the vessel, and the procedure repeats at the next control cycle.

    \subsection{Method Evaluation}
    
        \subsubsection{Prediction Model Evaluation}
        \label{sec:prediction_model_evaluation}
    
            The bilinear Koopman models trained on simulated and real-world data
            were evaluated on three simulated test trajectories and one real-world
            test trajectory, respectively. Open-loop predictions
            were initialized at each eligible sample from the measured
            state history in \eqref{eq:delay_embedded_lifted_state}
            and propagated using \eqref{eq:bilinear_koopman_model}
            with recorded actuator inputs and no measurement updates.
            Overlapping windows covering horizons of $2$, $6$,
            and $10~\mathrm{s}$ were evaluated, retaining only windows
            with sufficient initialization history and a complete
            horizon within the same trajectory.
    
            Predicted states were reconstructed in physical units
            using \eqref{eq:physical_state_reconstruction}.
            For $J$ windows of $H$ future prediction steps,
            position accuracy was measured by the average
            displacement error (ADE) and final displacement
            error (FDE):
            \begin{align}
                \mathrm{ADE}
                &=
                \frac{1}{JH}
                \sum_{j=1}^{J}\sum_{k=1}^{H}
                \|\hat{\mathbf{p}}_{j,k}-\mathbf{p}_{j,k}\|_2,
                \label{eq:eval_ade}\\
                \mathrm{FDE}
                &=
                \frac{1}{J}
                \sum_{j=1}^{J}
                \|\hat{\mathbf{p}}_{j,H}-\mathbf{p}_{j,H}\|_2,
                \label{eq:eval_fde}
            \end{align}
            where $\hat{\mathbf{p}}_{j,k}$ and $\mathbf{p}_{j,k}$
            are the predicted and measured planar positions.
            Surge, sway, yaw-rate, and heading errors were quantified by
            the root-mean-square error (RMSE) over all future prediction steps.
            At each prediction horizon, metrics were computed per test trajectory
            and summarized by their mean and sample standard deviation across trajectories.
    
        \subsubsection{Controller Evaluation}
        \label{sec:controller_evaluation}
    
            In simulation, BK-MPCC was compared with a LOS-PI baseline on three
            path-following benchmarks: slalom, custom track, and figure-eight.
            Both controllers used the same reference paths and the path
            representation described in Section~\ref{sec:mpcc_path_preprocessing}.
            In the real-world experiments, BK-MPCC was evaluated once on each of
            the three benchmarks using the same performance metrics.
            
            The baseline was adapted from the PX4-Autopilot
            differential-drive rover controller
            \cite{px4_differential_rover}, replacing pure-pursuit
            guidance with LOS guidance
            \cite{xu2023review}. Its desired heading was
            \begin{equation}
                \psi_d
                =\gamma-\operatorname{atan2}(e_y,\Delta),
                \label{eq:los_guidance}
            \end{equation}
            where $\gamma$ is the local path-tangent angle,
            $e_y$ is the cross-track error, positive to the left
            of the path, and $\Delta=1~\mathrm{m}$ is the
            look-ahead distance.
            Cascaded proportional heading and yaw-rate feedback
            and PI surge-speed feedback generated the commands
            \begin{equation}
                \begin{gathered}
                    \omega_d = K_\psi\operatorname{wrap}(\psi_d-\psi), \quad
                    \omega_c = \omega_d + K_\omega(\omega_d-\omega_z),\\
                    v_c = v_d + K_{p,v}(v_d-v_x) + K_{i,v}I_v.
                \end{gathered}
                \label{eq:los_control}
            \end{equation}
            where $\operatorname{wrap}$ maps angles to
            $[-\pi,\pi]$ and $I_v$ is the accumulated surge-speed
            error. Speed and yaw-rate commands were bounded
            and converted into normalized propulsion commands,
            prioritizing yaw-rate demand under actuator saturation.
            The gains were tuned empirically to
            $K_{\psi}=9.0$, $K_{\omega}=0.1$,
            $K_{p,v}=0.3$, and $K_{i,v}=1.5$,
            and held fixed across all benchmarks.
    
            BK-MPCC parameters were also tuned empirically
            (Table~\ref{tab:bk_mpcc_parameters}).
            The maximum virtual-speed $v_{\theta,\max}$ of $2.9~\mathrm{m/s}$,
            together with the progress reward, encouraged
            operation near the maximum vessel speed of
            approximately $2.8~\mathrm{m/s}$.
            The reverse-motion penalty discouraged backward
            realignment maneuvers observed in preliminary tests,
            while the command-variation weights of $100.0$
            suppressed erratic motion and degraded tracking
            observed with lower values.
    
            \begin{table}[t]
                \centering
                \caption{BK-MPCC parameters used in the controller evaluation.}
                \label{tab:bk_mpcc_parameters}
                \begin{tabular}{ll}
                    \toprule
                    Parameter & Value \\
                    \midrule
                    Maximum virtual-speed \(v_{\theta,\max}\)
                        & \(2.9~\mathrm{m/s}\) \\
                    Contouring weight \(q_{\mathrm c,k}\)
                        & \(25\) \\
                    Lag weight \(q_{\mathrm l,k}\)
                        & \(30\) \\
                    Heading weight \(q_{\mathrm h}\)
                        & \(5\) \\
                    Terminal contouring weight \(q_{\mathrm c,N}\)
                        & \(50\) \\
                    Terminal lag weight \(q_{\mathrm l,N}\)
                        & \(60\) \\
                    Progress weight \(q_{\mathrm{progress}}\)
                        & \(45\) \\
                    Reverse-motion weight \(q_{\mathrm{rev}}\)
                        & \(100\) \\
                    Actuator-effort matrix \(R\)
                        & \(\operatorname{diag}(0.005,0.005)\) \\
                    Command-variation matrix \(R_d\)
                        & \(\operatorname{diag}(100.0,100.0)\) \\
                    Virtual-speed variation weight \(q_{\Delta v_\theta}\)
                        & \(0.05\) \\
                    \midrule
                    Maximum QP iterations
                        & \(800\) \\
                    QP convergence tolerance
                        & \(10^{-5}\) \\
                    \bottomrule
                \end{tabular}
            \end{table}

            Both controllers operated at a nominal frequency of $20~\mathrm{Hz}$
            in simulation, and BK-MPCC used the same frequency in the real-world
            experiment. LOS-PI used a constant surge-speed reference of
            $2.8~\mathrm{m/s}$. Each controller-benchmark combination in
            simulation was repeated five times, yielding 30 runs in total.
            VRX Gazebo was restarted before each run.
            
            Performance was assessed through path RMSE, maximum path
            error, completion time, mean planar speed, and
            actuator-command total variation:
            \begin{equation}
                \mathrm{RMSE}_{\mathrm{path}}
                =
                \sqrt{
                    \frac{
                        \sum_{i\in\mathcal{I}_e}
                        (e_i^2+e_{i+1}^2)\Delta t_i
                    }{
                        2\sum_{i\in\mathcal{I}_e}\Delta t_i
                    }
                },
                \label{eq:controller_path_rmse}
            \end{equation}
            \begin{equation}
                \mathrm{TV}_{u}
                =
                \sum_{j\in\mathcal{I}_u}
                \|\mathbf{u}_{j+1}-\mathbf{u}_j\|_1,
                \label{eq:controller_command_tv}
            \end{equation}
            where $e_i$ is the Euclidean distance to the path
            projection defined in
            Section~\ref{sec:mpcc_path_preprocessing}, with
            $\Delta t_i=t_{i+1}-t_i$. The sets $\mathcal{I}_e$
            and $\mathcal{I}_u$ contain valid consecutive error
            and command intervals, respectively.
            Results are reported as the mean and sample standard
            deviation across repetitions.

\section{Results and Experimental Validation}

    \subsection{Bilinear Koopman Model Evaluation} \label{sec:koopman_evaluation_results}

\begin{figure*}[htbp]
            \centering
            \begin{minipage}[t]{0.45\textwidth}
                \vspace{0pt}
                \centering
                \includegraphics[width=\linewidth]
                    {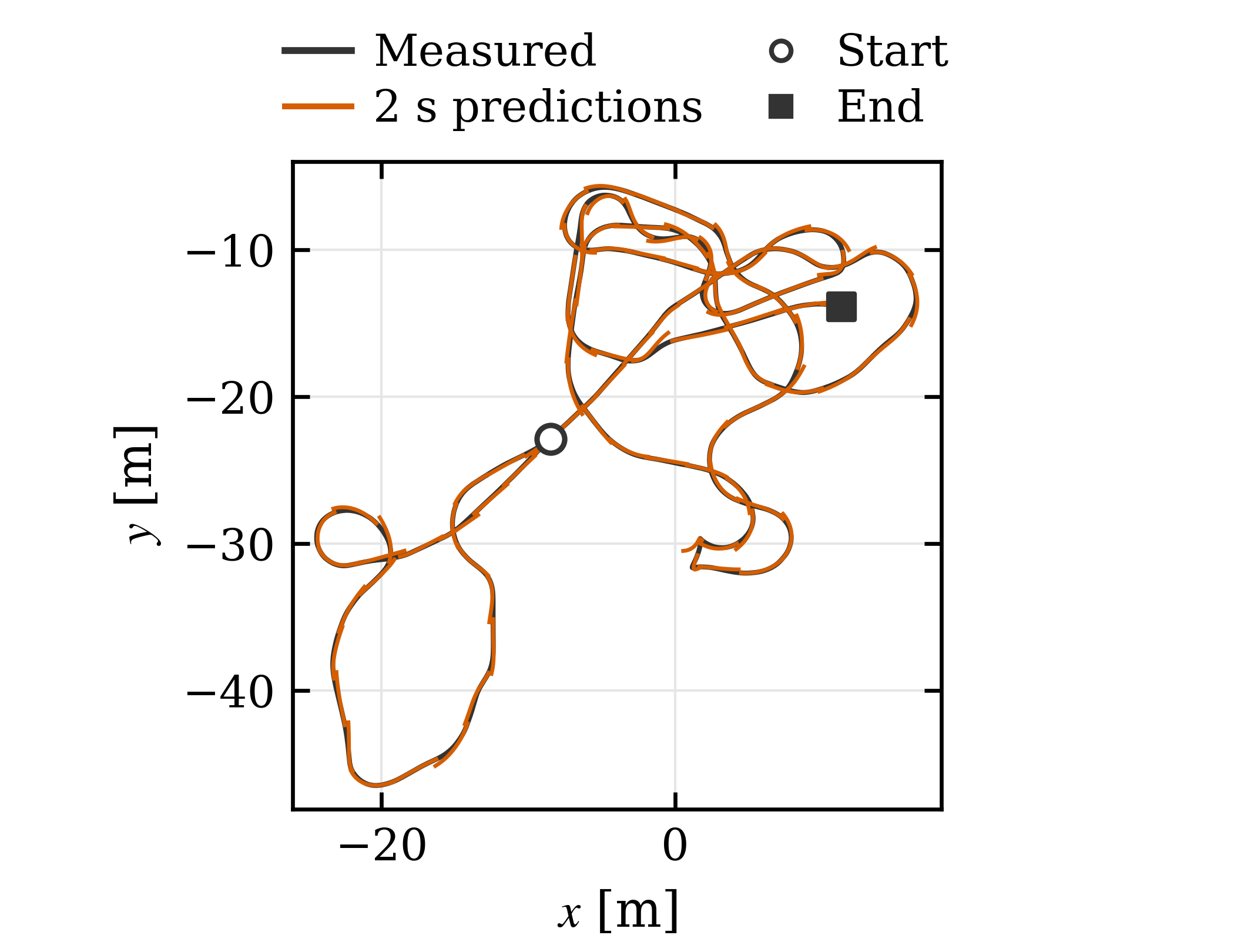}
                \caption{Measured evaluation trajectory and bilinear Koopman predictions (Real-world)}
                \label{fig:koopman_predictions_2s_real}
            \end{minipage}%
            \hspace{0.02\textwidth}%
            \begin{minipage}[t]{0.45\textwidth}
                \vspace{0pt}
                \centering
                \includegraphics[width=\linewidth]
                    {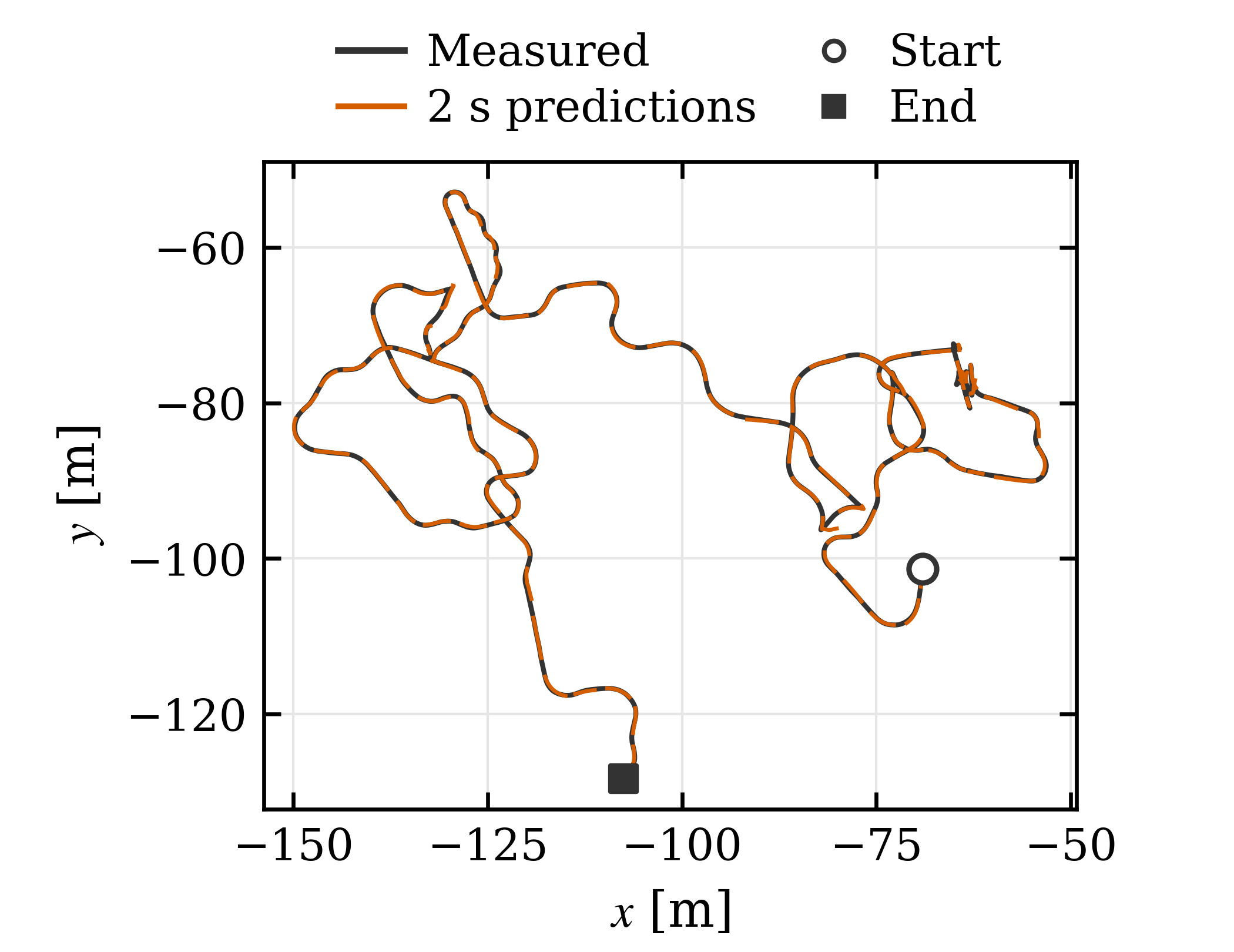}
                \caption{Measured evaluation trajectory and bilinear Koopman predictions (Simulation)}
                \label{fig:koopman_predictions_2s_sim}
            \end{minipage}
        \end{figure*}

        The bilinear Koopman models identified from simulated and real-world
        data were evaluated using the open-loop prediction procedure described
        in Section~\ref{sec:prediction_model_evaluation}.
        Table~\ref{tab:prediction_accuracy} reports the mean and sample
        standard deviation across three simulated test trajectories, and
        Table~\ref{tab:prediction_accuracy_real} reports the results for
        one real-world test trajectory.
        At the \(2~\mathrm{s}\) horizon used by BK-MPCC, the simulation model achieved a mean
        ADE of \(0.094~\mathrm{m}\), an FDE of \(0.164~\mathrm{m}\), and a
        heading RMSE of \(0.029~\mathrm{rad}\). On the real-world trajectory,
        the corresponding errors were \(0.130~\mathrm{m}\),
        \(0.327~\mathrm{m}\), and \(0.091~\mathrm{rad}\).
        Figs.~\ref{fig:koopman_predictions_2s_real}
        and~\ref{fig:koopman_predictions_2s_sim} show these open-loop
        predictions alongside the measured trajectories in the real-world
        and simulated settings, respectively.
        Prediction errors increased with the horizon in both settings.
        At \(10~\mathrm{s}\), ADE and FDE reached \(0.424~\mathrm{m}\) and
        \(0.894~\mathrm{m}\) in simulation and \(1.315~\mathrm{m}\) and
        \(3.328~\mathrm{m}\) on the real-world trajectory. The increase in
        surge prediction error was particularly pronounced on the real-world
        trajectory, where surge RMSE rose from \(0.469~\mathrm{m/s}\) at
        \(2~\mathrm{s}\) to \(3.188~\mathrm{m/s}\) at \(10~\mathrm{s}\).

        \begin{table*}[htbp]
            \caption{Bilinear Koopman model prediction accuracy (Simulation).}
            \label{tab:prediction_accuracy}
            \centering
            \footnotesize
            \setlength{\tabcolsep}{6pt}
            \begin{tabular}{ccccccc}
                \toprule
                \makecell{Horizon\\{}[s]} &
                \makecell{ADE\\{}[m]} &
                \makecell{FDE\\{}[m]} &
                \makecell{Heading RMSE\\{}[rad]} &
                \makecell{Surge RMSE\\{}[m/s]} &
                \makecell{Sway RMSE\\{}[m/s]} &
                \makecell{Yaw-rate RMSE\\{}[rad/s]} \\
                \midrule
                 2.0 & $0.094 \pm 0.014$ & $0.164 \pm 0.029$ & $0.029 \pm 0.006$ & $0.254 \pm 0.055$ & $0.101 \pm 0.025$ & $0.081 \pm 0.017$ \\
                 6.0 & $0.246 \pm 0.037$ & $0.492 \pm 0.056$ & $0.055 \pm 0.009$ & $0.422 \pm 0.188$ & $0.132 \pm 0.038$ & $0.107 \pm 0.031$ \\
                10.0 & $0.424 \pm 0.047$ & $0.894 \pm 0.040$ & $0.071 \pm 0.008$ & $0.505 \pm 0.297$ & $0.140 \pm 0.044$ & $0.116 \pm 0.038$ \\
                \bottomrule
            \end{tabular}
        \end{table*}

        \begin{table}[htbp]
            \caption{Bilinear Koopman model prediction accuracy (Real-world).}
            \label{tab:prediction_accuracy_real}
            \centering
            \footnotesize
            \setlength{\tabcolsep}{3pt}
            \begin{adjustbox}{max width=\columnwidth}
                \begin{tabular}{@{}ccccccc@{}}
                    \toprule
                    \makecell{Horizon\\{}[s]} &
                    \makecell{ADE\\{}[m]} &
                    \makecell{FDE\\{}[m]} &
                    \makecell{Heading\\RMSE\\{}[rad]} &
                    \makecell{Surge\\RMSE\\{}[m/s]} &
                    \makecell{Sway\\RMSE\\{}[m/s]} &
                    \makecell{Yaw-rate\\RMSE\\{}[rad/s]} \\
                    \midrule
                     2.0 & $0.130$ & $0.327$ & $0.091$ & $0.469$ & $0.204$ & $0.143$ \\
                     6.0 & $0.635$ & $1.492$ & $0.164$ & $2.367$ & $0.899$ & $0.405$ \\
                    10.0 & $1.315$ & $3.328$ & $0.201$ & $3.188$ & $1.224$ & $0.514$ \\
                    \bottomrule
                \end{tabular}
            \end{adjustbox}
        \end{table}

    \subsection{BK-MPCC comparison with baseline controller} \label{sec:baseline_comparison}

        The closed-loop performance of BK-MPCC was compared with the LOS-PI
        baseline in simulation using the procedure described in
        Section~\ref{sec:controller_evaluation}. Table~\ref{tab:controller_comparison}
        reports the mean and sample standard deviation over five runs per
        controller and benchmark.
        Relative to LOS-PI, BK-MPCC reduced mean path RMSE by approximately
        \(74\%\) on the slalom, \(69\%\) on the custom track, and \(50\%\)
        on the figure-eight. The corresponding reductions in mean maximum
        path error were \(71\%\), \(63\%\), and \(43\%\), respectively.
        BK-MPCC achieved its largest tracking gains on the slalom and custom
        track, with a mean path RMSE below \(0.10~\mathrm{m}\) on both.
        These gains are consistent with the controller's ability to anticipate
        turns over its \(2~\mathrm{s}\) prediction horizon. By accounting for
        upcoming path curvature and the predicted vessel response, BK-MPCC can
        adjust thrust before turn entry, potentially reducing overshoot and
        the need for subsequent corrections.
        BK-MPCC also shortened mean completion time by \(6.13~\mathrm{s}\)
        on the slalom, \(3.41~\mathrm{s}\) on the custom track, and
        \(1.63~\mathrm{s}\) on the figure-eight. Mean planar speeds were
        similar on all three benchmarks. On the custom track, BK-MPCC
        finished sooner even at a slightly lower mean speed
        (\(2.259~\mathrm{m/s}\) versus \(2.266~\mathrm{m/s}\) for LOS-PI).
        This result illustrates the value of accurate path following in
        time-critical applications such as autonomous racing.
        Mean actuator-command total variation decreased by approximately
        \(78\%\) on the slalom, \(89\%\) on the custom track, and \(91\%\)
        on the figure-eight. Across all three simulated benchmarks, BK-MPCC
        therefore achieved lower tracking errors and shorter completion times
        with substantially less cumulative variation in propulsion commands.

        \begin{table*}[htbp]
            \caption{Comparison of BK-MPCC and LOS-PI performance (simulation).}
            \label{tab:controller_comparison}
            \centering
            \footnotesize
            \setlength{\tabcolsep}{6pt}
            \begin{tabular}{ccccccc}
                \toprule
                Benchmark &
                Controller &
                \makecell{Path RMSE\\{}[m]} &
                \makecell{Maximum error\\{}[m]} &
                \makecell{Completion time\\{}[s]} &
                \makecell{Mean speed\\{}[m/s]} &
                \makecell{Command TV\\{}[-]} \\
                \midrule
                Slalom & BK-MPCC & $\mathbf{0.098} \pm 0.005$ & $\mathbf{0.237} \pm 0.026$ & $\mathbf{43.85} \pm 0.13$ & $\mathbf{2.021} \pm 0.010$ & $\mathbf{40.90} \pm 0.67$ \\
                       & LOS-PI  & $0.372 \pm 0.001$ & $0.810 \pm 0.020$ & $49.98 \pm 0.19$ & $1.967 \pm 0.010$ & $188.47 \pm 3.09$ \\
                \midrule
                Custom Track & BK-MPCC & $\mathbf{0.091} \pm 0.011$ & $\mathbf{0.256} \pm 0.024$ & $\mathbf{42.58} \pm 0.16$ & $2.259 \pm 0.027$ & $\mathbf{17.72} \pm 0.42$ \\
                             & LOS-PI  & $0.295 \pm 0.003$ & $0.684 \pm 0.026$ & $45.99 \pm 0.11$ & $\mathbf{2.266} \pm 0.014$ & $163.33 \pm 5.72$ \\
                \midrule
                Figure-eight & BK-MPCC & $\mathbf{0.106} \pm 0.006$ & $\mathbf{0.243} \pm 0.029$ & $\mathbf{33.21} \pm 0.14$ & $\mathbf{2.491} \pm 0.018$ & $\mathbf{7.88} \pm 0.41$ \\
                             & LOS-PI  & $0.213 \pm 0.004$ & $0.426 \pm 0.022$ & $34.84 \pm 0.05$ & $2.455 \pm 0.010$ & $90.83 \pm 3.19$ \\
                \bottomrule
            \end{tabular}
        \end{table*}

    \subsection{Real-World Evaluation of BK-MPCC} \label{sec:bk_mpcc_real_world_evaluation}
    
\begin{figure*}[!htbp]
            \centering
            \includegraphics[width=0.75\textwidth]
                {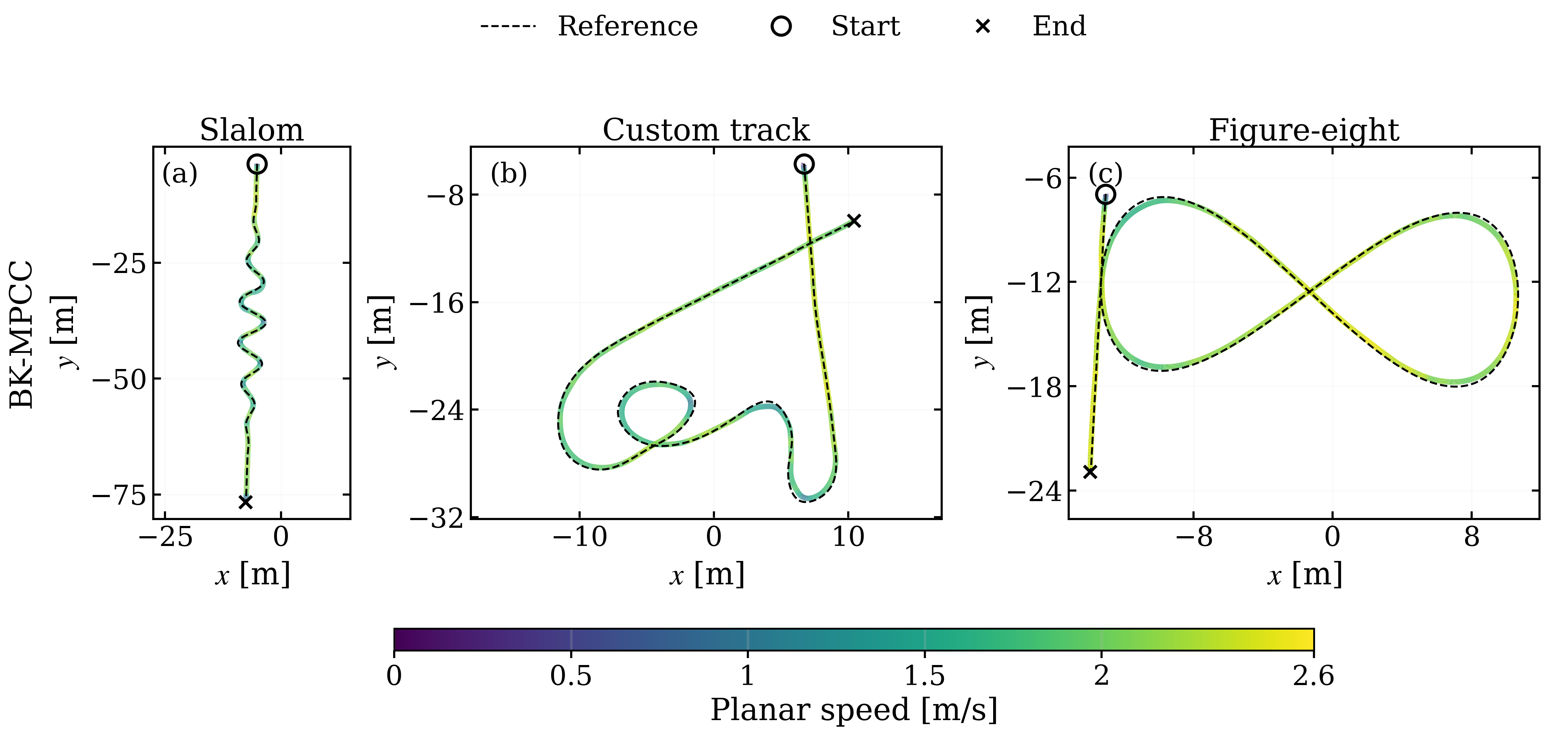}
            \caption{Real-world BK-MPCC path-following planar speed on three benchmark trajectories.}
            \label{fig:bk_mpcc_path_follow_heatmap_real}
        \end{figure*}

        BK-MPCC was successfully validated on the physical vessel in one run
        per benchmark (Table~\ref{tab:bk_mpcc_real_world}). Fig.~\ref{fig:bk_mpcc_path_follow_heatmap_real} shows the benchmark
        trajectories colored by USV planar speed. On each benchmark,
        the median solve time on the NVIDIA Jetson AGX Orin was approximately
        \(25~\mathrm{ms}\), about half the \(50~\mathrm{ms}\) control period,
        supporting onboard operation at a nominal \(20~\mathrm{Hz}\).
        Path RMSE remained below \(0.18~\mathrm{m}\) in all three runs and
        exceeded the corresponding simulation means in
        Table~\ref{tab:controller_comparison} by only \(2.3\)--\(8.0~\mathrm{cm}\),
        indicating a small sim-to-real gap in absolute tracking error on the
        tested paths. The physical vessel achieved lower mean planar speeds
        and longer completion times on all three paths. Given the vessel's
        small size, even modest waves may have contributed to the lower speeds.

        \begin{table}[htbp]
            \caption{Real-world BK-MPCC performance and median solve time.}
            \label{tab:bk_mpcc_real_world}
            \centering
            \footnotesize
            \setlength{\tabcolsep}{3pt}
            \begin{adjustbox}{max width=\columnwidth}
                \begin{tabular}{@{}lcccccc@{}}
                    \toprule
                    Benchmark &
                    \makecell{Path\\RMSE\\{}[m]} &
                    \makecell{Maximum\\error\\{}[m]} &
                    \makecell{Completion\\time\\{}[s]} &
                    \makecell{Mean\\speed\\{}[m/s]} &
                    \makecell{Command\\TV\\{}[-]} &
                    \makecell{Median\\solve time\\{}[ms]} \\
                    \midrule
                    Slalom       & $0.178$ & $0.488$ & $47.67$ & $1.814$ & $25.80$ & $25.55$ \\
                    Custom Track & $0.142$ & $0.382$ & $50.05$ & $1.911$ & $19.74$ & $24.72$ \\
                    Figure-eight & $0.129$ & $0.278$ & $38.03$ & $2.180$ & $11.01$ & $24.62$ \\
                    \bottomrule
                \end{tabular}
            \end{adjustbox}
        \end{table}

\section{Conclusion}

    This work presented a bilinear Koopman MPCC that uses a
    predictor learned from vessel measurements to jointly optimize path
    progress and propulsion commands. Across three simulated benchmarks,
    BK-MPCC reduced mean path RMSE by approximately 50--74\% and
    actuator-command total variation by 78--91\% relative to the LOS-PI
    baseline, while shortening completion times on all three paths.
    The method was successfully validated on the physical vessel in one
    run per benchmark. Path RMSE remained below \(0.18~\mathrm{m}\) in
    all three runs at mean planar speeds of \(1.81\)--\(2.18~\mathrm{m/s}\).





\bibliographystyle{RAL_template/IEEEtran}
\bibliography{RAL_template/IEEEabrv,RAL_template/ral_bstcontrol,RAL_template/IEEE_references}

\end{document}